\documentclass[10pt,letterpaper,twocolumn]{IEEEtran}
\usepackage{amsmath,amssymb}
\usepackage{graphicx}
\usepackage{placeins}
\usepackage{algorithm}
\usepackage[noend]{algpseudocode}
\algrenewcommand\algorithmicrequire{\textbf{Input:}}
\algrenewcommand\algorithmicensure{\textbf{Output:}}
\algrenewcommand\algorithmicindent{0.9em}
\usepackage{booktabs}
\usepackage{siunitx}
\usepackage[nocompress]{cite}
\usepackage[colorlinks=true,allcolors=blue]{hyperref}
\graphicspath{{figures/}}

\newcommand{\RadarAbstract}[4]{%
  \IEEEaftertitletext{%
    \noindent\begin{minipage}[t]{0.55\textwidth}
      \vspace{0pt}%
      \begin{abstract}#3\end{abstract}%
      \begin{IEEEkeywords}#4\end{IEEEkeywords}%
    \end{minipage}\hfill%
    \begin{minipage}[t]{0.42\textwidth}
      \vspace{0pt}%
      \centering
      \includegraphics[width=\linewidth]{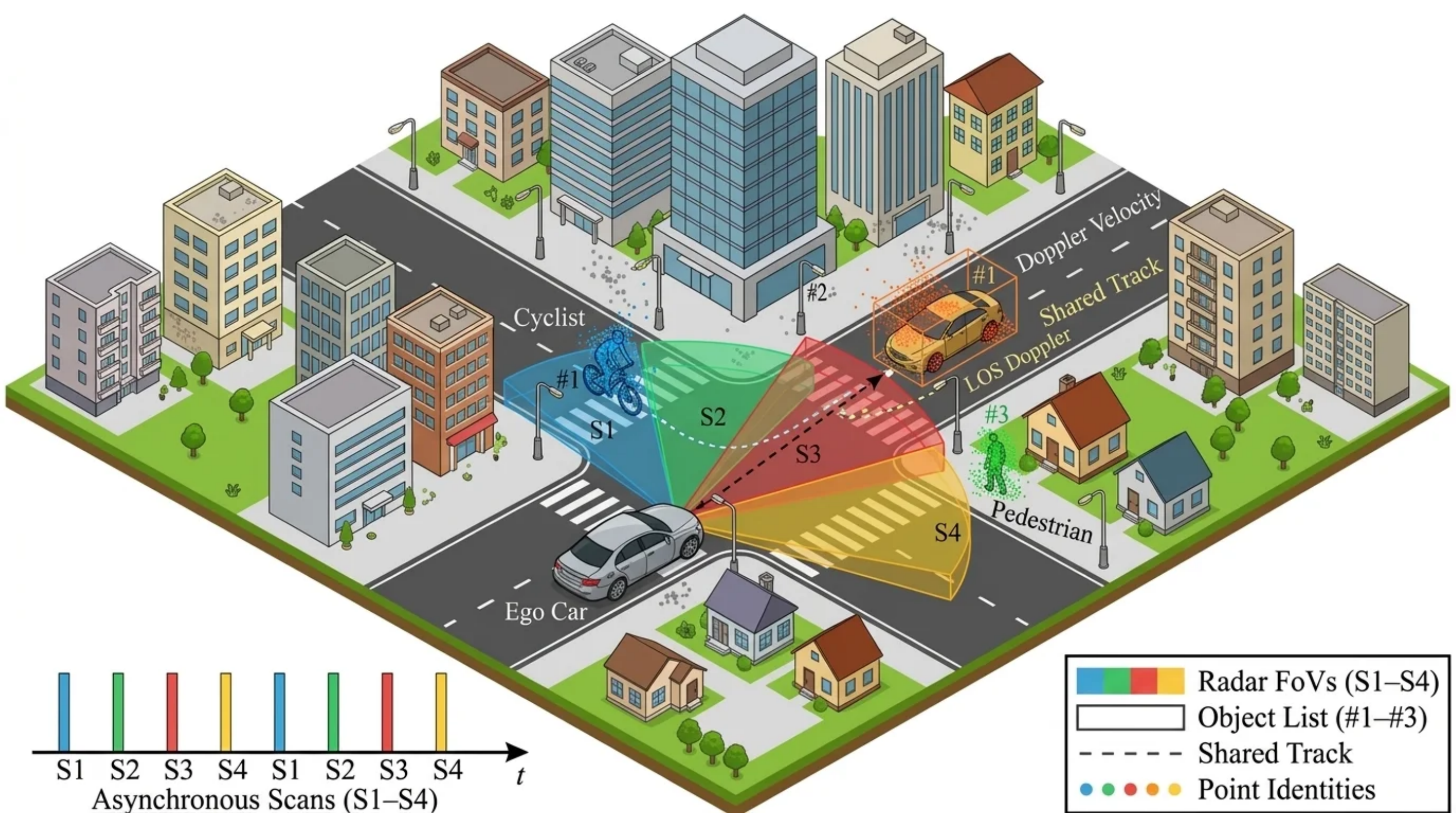}\par
      \smallskip
      {\footnotesize\raggedright\textbf{#1} #2\par}%
    \end{minipage}\par
    \vspace{1em}%
  }%
}

\begin{document}
\linespread{0.94}\selectfont

\title{Unified Hypothesis-Driven Multi-Object Tracking and Point Cloud Segmentation for Asynchronous Automotive Radars}

\author{Honglin~He and Minti~Liu%
\thanks{Corresponding author: Minti Liu.}%
\thanks{H. He is with Sichuan University, Chengdu, China.}%
\thanks{M. Liu is with the School of Electrical, Computer and Telecommunications Engineering, University of Wollongong, Wollongong, NSW 2522, Australia (e-mail: {mintil@uow.edu.au}).}}

\RadarAbstract
{Autonomous driving scenario}
{Shared track hypotheses connect asynchronous multi-radar fusion with object tracking and consistent return labeling.}
{Sparse radar returns, irregular scan times, and intermittent visibility make it difficult to track road users and consistently identify their individual returns. We propose a unified hypothesis-driven framework that fuses detections at their acquisition times using position, line-of-sight Doppler, and field-of-view-dependent existence evidence. Updating a shared set of hypotheses lets each radar contribute to a persistent identity as the object moves across views. Heading-aligned extent gates and Doppler preference use these hypotheses to label weak returns and returns from unassociated detections. Tentative and temporarily withheld tracks can supply labels before or between reports. Fragment reconciliation and separate survival and reporting scores preserve identities through observation gaps while screening unreliable tracks from the object list. On RadarScenes, the framework yields higher tracking accuracy, fewer duplicate tracks, and stronger early instance association than conventional approaches. An evaluation on TruckScenes assesses cross-platform transfer without retraining.}
{Automotive radar, asynchronous sensor fusion, multi-object tracking, point cloud segmentation, track~identity~preservation.}

\maketitle
\thispagestyle{plain}
% ---------------------------------------------------------------------------
% Queue the methodology overview for the top of page 2. It is cited in Section III.
\begin{figure*}[!t]
\centering
\includegraphics[width=0.78\textwidth]{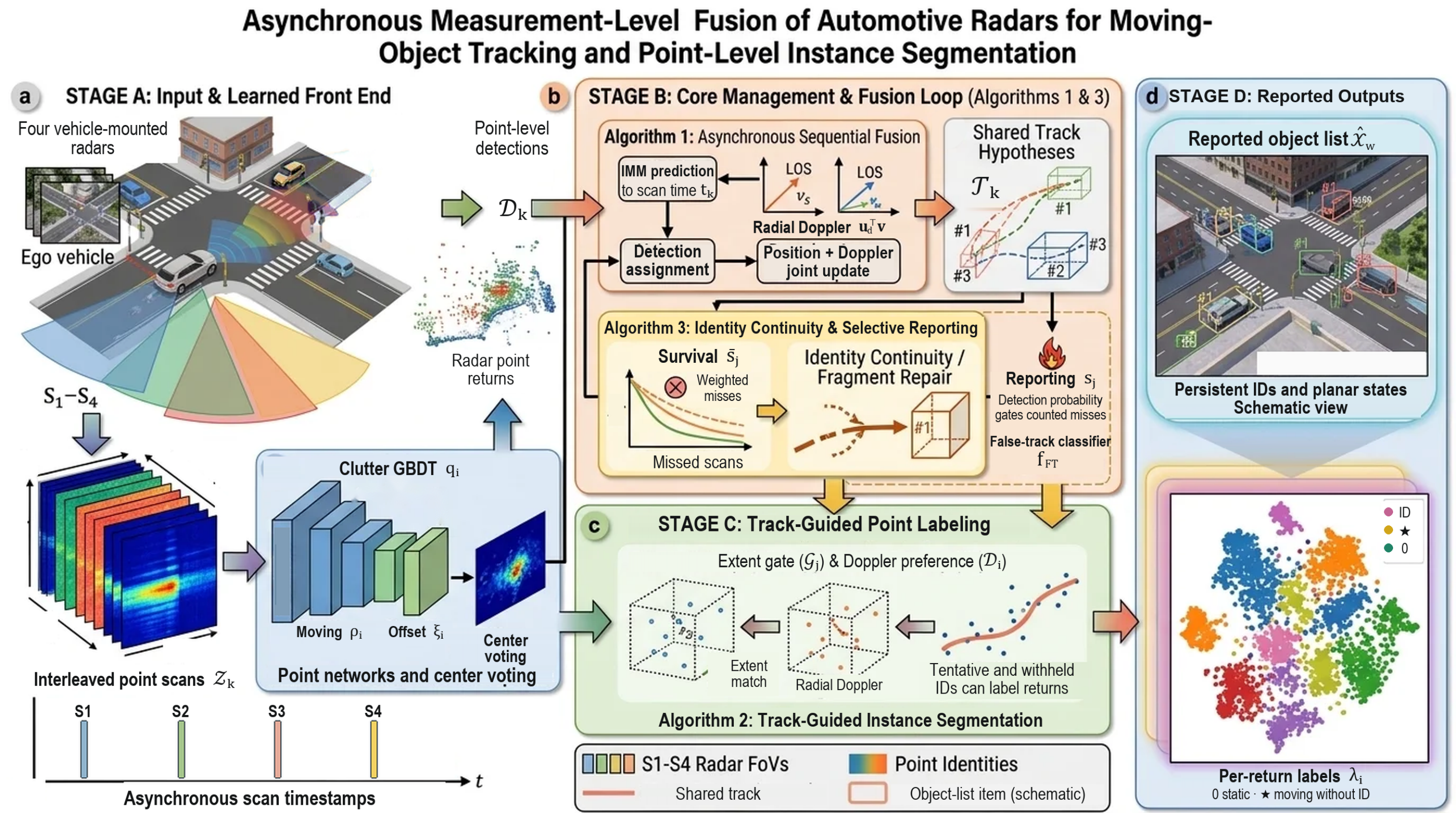}
\caption{Shared-hypothesis radar fusion. (a) Interleaved scans and center voting. (b) Sequential fusion and track management. (c) Return labeling. (d) Object tracks and return identities. The street scene, inputs, and outputs are schematic.}
\label{fig:overview}
\end{figure*}
\section{Introduction}
\label{sec:intro}
\IEEEPARstart{A}{utomotive} radar perception requires consistent object and return identities despite sparse observations, irregular scan times, and intermittent visibility. A road user's viewing geometry and line-of-sight Doppler change as it crosses radar fields of view (FoVs). Clutter, multipath, and residual ego-motion errors can also mimic target motion \cite{kopp2023clutter}. These effects complicate association during handovers and observation gaps and can lead to duplicate or spurious tracks.

\emph{Asynchronous multi-view association.} Track-to-track fusion combines independently estimated local tracks \cite{aeberhard2012track}. Sparse returns and limited FoV overlap can impair both local track initialization and cross-sensor association. Centralized fusion associates measurements directly with shared hypotheses. ModTrack fuses position and covariance estimates using an identity-informed probability hypothesis density (PHD) filter \cite{iyer2026modtrack}. In automotive radar fusion, association must account for changing sight lines, Doppler projections, and irregular scan timing. It must also distinguish a missed detection within a radar's FoV from a gap in coverage.

\emph{Identity-consistent return segmentation.} Radar instance segmentation uses semantic clustering or moving-instance transformers \cite{liu2023radarinstance,zeller2024radarinstance}. Radar Tracker associates instances using geometry and appearance and compares its association strategy with CenterPoint-style \cite{yin2021centerpoint} and AB3DMOT-style \cite{weng2020ab3dmot} methods on a shared backbone \cite{zeller2024radartracker}. NextStop combines LiDAR tracking and segmentation to assign point identities \cite{alkalay2025nextstop}. Weak returns and incomplete detections are still difficult to label consistently. A system that labels returns from reported tracks alone cannot use tentative hypotheses before confirmation.

\emph{Identity continuity.} Interacting multiple-model estimation adapts to changing target dynamics \cite{blom1988imm}. Integrated probabilistic data association accounts for missed detections when estimating target existence \cite{musicki1994ipda}. Gaussian mixture PHD filters model births, clutter, and missed detections \cite{vo2006gmphd,panta2009data,ristic2012adaptive}, and extended-object filters account for multiple returns per object \cite{granstrom2020pmbm,scheel2019tracking}. Using one score to decide both survival and reporting ties identity retention to the reporting threshold. When observations drop out, separate decisions let a hypothesis retain its identity while unreliable tracks are screened from the object list.

To address these challenges jointly, we propose a unified framework in which persistent track hypotheses support cross-radar fusion, return labeling, and selective reporting. The shared hypotheses accumulate evidence across radars, and all live hypotheses, including tentative and withheld tracks, can assign return identities independently of reporting.

\begin{enumerate}
	\item We fuse detections at their acquisition times using radar-specific geometry, line-of-sight Doppler, and FoV-dependent existence evidence. The tracker penalizes a miss only within its coverage.
	\item We use heading-aligned extent gates and Doppler preference to associate weak returns and unassociated detections with live hypotheses. This lets tentative tracks supply persistent labels before confirmation.
	\item We reconcile track fragments and separate survival and reporting scores to retain identities through observation gaps. Detection-probability gating and false-track screening govern which tracks enter the object list.
\end{enumerate}

Section~\ref{sec:overview} formulates the radar measurement and dual-output problem. Section~\ref{sec:method} presents the framework, and Section~\ref{sec:results} reports the comparisons, ablations, robustness, and transfer results. Section~\ref{sec:conclusion} summarizes the findings.
% ---------------------------------------------------------------------------
\section{Radar Measurement Model and Dual-Output Problem Formulation}
\label{sec:overview}
Let $r\in\mathcal{R}=\{1,\ldots,N_\mathrm{R}\}$ index the radars, where $N_\mathrm{R}$ is the number of sensors and $\phi_r$ is the mounting azimuth of radar $r$ \cite{schumann2021radarscenes}. The calibrated mounting poses and ego odometry determine its world-frame position $\mathbf{m}_r(t)$ and boresight $\psi_r(t)$. Let $\bar\delta_\mathrm{rad}$ and $\bar\delta_\mathrm{scan}$ denote the mean scan intervals per radar and across the interleaved stream, respectively (Fig.~\ref{fig:overview}(a)). Radar $r_k$ acquires scan $k$ at $t_k$, yielding $\mathcal{Z}_k=\{\mathbf{z}_i\}_{i\in\mathcal{I}_k}$, where $\mathcal{I}_k$ indexes the returns. Each return $\mathbf{z}_i=(R_i,\theta_i,\tilde v_i,\sigma_i)$ contains range, azimuth, ego-motion-compensated radial velocity, and radar cross section. Its world-frame position is
\begin{equation}
	\mathbf{p}_i=\mathbf{m}_{r_k}(t_k)+R_i
	\begin{bmatrix}
		\cos(\psi_{r_k}(t_k)+\theta_i)\\
		\sin(\psi_{r_k}(t_k)+\theta_i)
	\end{bmatrix}.
	\label{eq:return}
\end{equation}
For $R_i>0$, the unit line-of-sight vector is $\mathbf{u}_i=(\mathbf{p}_i-\mathbf{m}_{r_k}(t_k))/R_i$. Propagating range and azimuth uncertainties gives the world-frame position covariance $\boldsymbol{\Sigma}_i$ \cite{schumann2021radarscenes}. This representation uses a common spatial frame while retaining each radar's observation geometry and Doppler.

For each window $\mathcal{W}_w=[t_0+w\Delta,t_0+(w+1)\Delta)$ of duration $\Delta$, we output an object list $\hat{\mathcal{X}}_w=\{(\ell,\hat{\mathbf{x}}_\ell)\}$ with persistent identity $\ell$ and state $\hat{\mathbf{x}}_\ell=[p_x,p_y,v_x,v_y,\omega]^\top$ (planar position, velocity, and turn rate $\omega$). Each return receives a label $\lambda_i\in\{\lambda_\mathrm{st},\lambda_\mathrm{u}\}\cup\mathbb{Z}_{>0}$. The reserved labels $\lambda_\mathrm{st}$ and $\lambda_\mathrm{u}$ denote static returns and moving returns without an assigned instance, respectively. An assigned return takes its instance identity $\ell\in\mathbb{Z}_{>0}$. Both outputs use only scans with $t_k<t_0+(w+1)\Delta$.

The goal is to maintain one persistent track per object across overlapping and successive FoVs $\mathcal{F}_r$ and to label its returns consistently, including weak returns below the detection threshold. During short gaps, an internal identity should persist even if reporting is suspended.
% ------------------------------------------------------------------------
\section{Unified Hypothesis-Driven Asynchronous Radar Fusion and Return Labeling}
\label{sec:method}
The two outputs share the live confirmed and tentative hypotheses $\mathcal{T}_k$ (Fig.~\ref{fig:overview}). Algorithm~\ref{alg:fusion} updates their states at each scan's acquisition time. Algorithm~\ref{alg:labels} assigns provisional return identities, and Algorithm~\ref{alg:lifecycle} manages survival, reporting, and fragment reconciliation. At window closure, we finalize the buffered labels and emit the screened object list. Surviving hypotheses carry over to the next window. The \hyperref[sec:settings]{implementation settings} specify the parameter values used in the experiments.
\subsection{Center-Voting-Based Detection Generation}
\label{sec:frontend}
A gradient-boosted decision tree \cite{ke2017lightgbm} estimates clutter probability $q_i$ for each return. An ensemble of $N_\mathrm{net}$ point networks uses $q_i$ as an input \cite{wang2019dgcnn}. Averaging the network predictions gives the moving probability $\rho_i\in[0,1]$ and centroid offset $\boldsymbol{\xi}_i\in\mathbb{R}^2$. Each return votes at $\mathbf{b}_i=\mathbf{p}_i+\boldsymbol{\xi}_i$, with $\mathbf{p}_i$ from \eqref{eq:return}. Following center voting \cite{qi2019votenet}, we define an undirected graph $\mathcal{G}_k^{\mathrm{vote}}=(\mathcal{V}_k,\mathcal{E}_k)$ by
\begin{subequations}\label{eq:votegraph}
	\begin{align}
		\mathcal{V}_k &= \{i\in\mathcal{I}_k:\rho_i\ge\tau\},\label{eq:votenodes}\\
		\mathcal{E}_k &= \big\{\{i,j\}\in\tbinom{\mathcal{V}_k}{2}:
		\lVert\mathbf{b}_i-\mathbf{b}_j\rVert_2\le\epsilon\big\},\label{eq:voteedges}
	\end{align}
\end{subequations}
where $\binom{\mathcal{V}_k}{2}$ denotes unordered vertex pairs, $\tau$ is the moving-probability threshold, and $\epsilon$ is the connectivity threshold in vote space. Each connected component forms a detection (Fig.~\ref{fig:overview}(a)). A multi-return detection is a cluster, and a single-return detection is a singleton. Detection $d$ has centroid $\mathbf{p}_d$, covariance $\mathbf{R}_d$, centroid line of sight $\mathbf{u}_d$, median radial velocity $v_d$, and robust spread $\sigma_{v,d}$. Voting joins reflections dispersed across extended objects, and the Doppler statistics limit the influence of outliers.
\subsection{Geometry- and Visibility-Aware Asynchronous Fusion}
\label{sec:tracker}
\emph{Interval-dependent motion prediction.} We use an interacting multiple-model (IMM) filter \cite{blom1988imm} with $N_\mathrm{m}$ modes comprising constant velocity (CV), CV with increased process noise ($\mathrm{CV}^+$), and coordinated turn (CT). For scan interval $\delta=t_k-t_{k-1}\ge0$ and mean sojourn time $T_a>0$ of mode $a$, the transition probabilities are
\begin{subequations}\label{eq:mode}
	\begin{align}
		\pi_{aa}(\delta)&=e^{-\delta/T_a},\\
		\pi_{ab}(\delta)&=\frac{1-\pi_{aa}(\delta)}{N_\mathrm{m}-1},\quad b\ne a.
	\end{align}
\end{subequations}
The transition matrix distributes the probability of leaving a mode equally among the remaining modes. The probability $\prod_m\pi_{aa}(\delta_m)=e^{-\sum_m\delta_m/T_a}$ of remaining in mode $a$ without switching depends only on total elapsed time.

\emph{Geometry-aware update and association.} Detection $d$ in scan $k$ updates shared hypotheses through
\begin{subequations}\label{eq:meas}
	\begin{align}
		\mathbf{y}_d=\begin{bmatrix}\mathbf{p}_d\\ v_d\end{bmatrix}
		&=\begin{bmatrix}\mathbf{p}\\ \mathbf{u}_d^\top\mathbf{v}\end{bmatrix}+\mathbf{n}_d,\\
		\mathbf{n}_d&\sim\mathcal{N}\big(\mathbf{0},\tilde{\mathbf{R}}_{jd}\big),
	\end{align}
\end{subequations}
where $\mathbf{p}$ and $\mathbf{v}$ are target position and planar velocity. The covariance $\tilde{\mathbf{R}}_{jd}=\operatorname{blkdiag}(\mathbf{R}_d+\mathbf{E}_j,\sigma_{v,d}^2)$ incorporates $\mathbf{E}_j=\mathbf{Q}(\psi_j)\operatorname{diag}(a_\mathrm{l}^2,a_\mathrm{w}^2)\mathbf{Q}(\psi_j)^\top$ to account for viewpoint-dependent centroid shifts. The matrix $\mathbf{Q}(\psi_j)$ rotates track-aligned coordinates to world coordinates using heading $\psi_j$. For direction $q\in\{\mathrm{l},\mathrm{w}\}$, the uncertainty scale is $a_q=A_q+B_qe_{q,j}$, where $A_q$ is the offset, $B_q$ is the extent weight, and $e_{q,j}$ is the estimated extent. Diverse sight lines provide complementary velocity projections for planar velocity estimation (Fig.~\ref{fig:overview}(b)).

With the innovation covariance $\mathbf{S}_{jd}$ and squared Mahalanobis distance $D_{jd}^2$ for track $j$ and detection $d$, we assign clusters to tracks by
\begin{equation}
	\mathcal{A}_k=\operatorname*{arg\,min}_{\mathcal{A}\in\mathfrak{A}_k}
	\sum_{(j,d)\in\mathcal{A}} C_{jd},
	\label{eq:assoc}
\end{equation}
where $\mathfrak{A}_k$ denotes the set of maximum-cardinality one-to-one matchings over feasible track--detection pairs. Pairwise feasibility and association cost are jointly defined by
\begin{subequations}\label{eq:pairgate}
	\begin{align}
		\mathcal{B}_{jd}&\triangleq(D_{jd}^2\le\zeta_\mathrm{a})
		\land\big(\lVert\mathbf{p}_d-\hat{\mathbf{p}}_j\rVert_2\le d_\mathrm{a}\big),\label{eq:pairgate-feasible}\\
		C_{jd}&=D_{jd}^2+\ln\lvert\mathbf{S}_{jd}\rvert.\label{eq:pairgate-cost}
	\end{align}
\end{subequations}
The gate uses a squared Mahalanobis threshold $\zeta_\mathrm{a}$ and a spatial distance limit $d_\mathrm{a}$. Under Gaussian innovations, $C_{jd}$ equals twice the negative log-likelihood up to a constant. The log determinant accounts for uncertainty volume. The Hungarian algorithm solves \eqref{eq:assoc} under the feasibility and cardinality constraints. We then pool compatible singletons with the primary matches and update each matched track once per scan.

\emph{Visibility-aware existence evidence.} Let $\mathcal{R}_j$ contain radars that detected track $j$ before scan $k$. The nominal single-score increment is
\begin{equation}
	\Delta s_j=
	\begin{cases}
		s_\mathrm{hit}-s_\mathrm{sgl}\mathbb{I}_j^\mathrm{sgl}
		+s_\mathrm{new}\mathbb{I}[r_k\notin\mathcal{R}_j],
		& j\ \text{updated},\\
		-s_\mathrm{miss}\,\mathbb{I}[\hat{\mathbf{p}}_j\in\mathcal{F}_{r_k}],
		& \text{otherwise}.
	\end{cases}
	\label{eq:score}
\end{equation}
Here $\mathbb{I}[\cdot]$ is the indicator function. The base hit increment is $s_\mathrm{hit}$, with a discount $s_\mathrm{sgl}$ for singleton-only updates ($\mathbb{I}_j^\mathrm{sgl}$) and a bonus $s_\mathrm{new}$ for the first hit from a new radar. The miss penalty has magnitude $s_\mathrm{miss}$ and applies only within $\mathcal{F}_{r_k}$. This nominal FoV extends by $\alpha_\mathrm{F}$ on either side of the boresight up to range $R_\mathrm{F}$, so unavailable observations during handovers and coverage gaps incur no penalty.

\begin{algorithm}[H]
	\caption{Asynchronous hypothesis fusion}
	\label{alg:fusion}
	\footnotesize
	\begin{algorithmic}[1]
		\Require Time-ordered radar scans $\mathcal{Z}_k$, radar IDs $r_k$, and initial timestamp $t_0$
		\Ensure Shared hypotheses $\mathcal{T}_k$, object list $\hat{\mathcal{X}}_w$, and return labels $\lambda_i$
		\State Initialize $w=0$
		\ForAll{scans $k=1,2,\dots$}
		\While{$t_0+(w+1)\Delta\le t_k$}
		\State Generate the screened object list and finalize buffered return labels
		\State Advance the window index $w$
		\EndWhile
		\State Generate detections $\mathcal{D}_k$ from $\mathcal{Z}_k$ (Section~\ref{sec:frontend})
		\State Predict each track over $\delta=t_k-t_{k-1}$ using \eqref{eq:mode}
		\State Associate clusters via \eqref{eq:assoc} and singletons via \eqref{eq:repair-singleton}
		\State Aggregate associated returns and update each matched track once using \eqref{eq:meas}
		\State Maintain shared hypotheses $\mathcal{T}_k$ and buffer return identities using Algorithm~\ref{alg:lifecycle}
		\EndFor
	\end{algorithmic}
\end{algorithm}

\begin{figure}[!b]
	\centering
	\includegraphics[width=1.00\columnwidth]{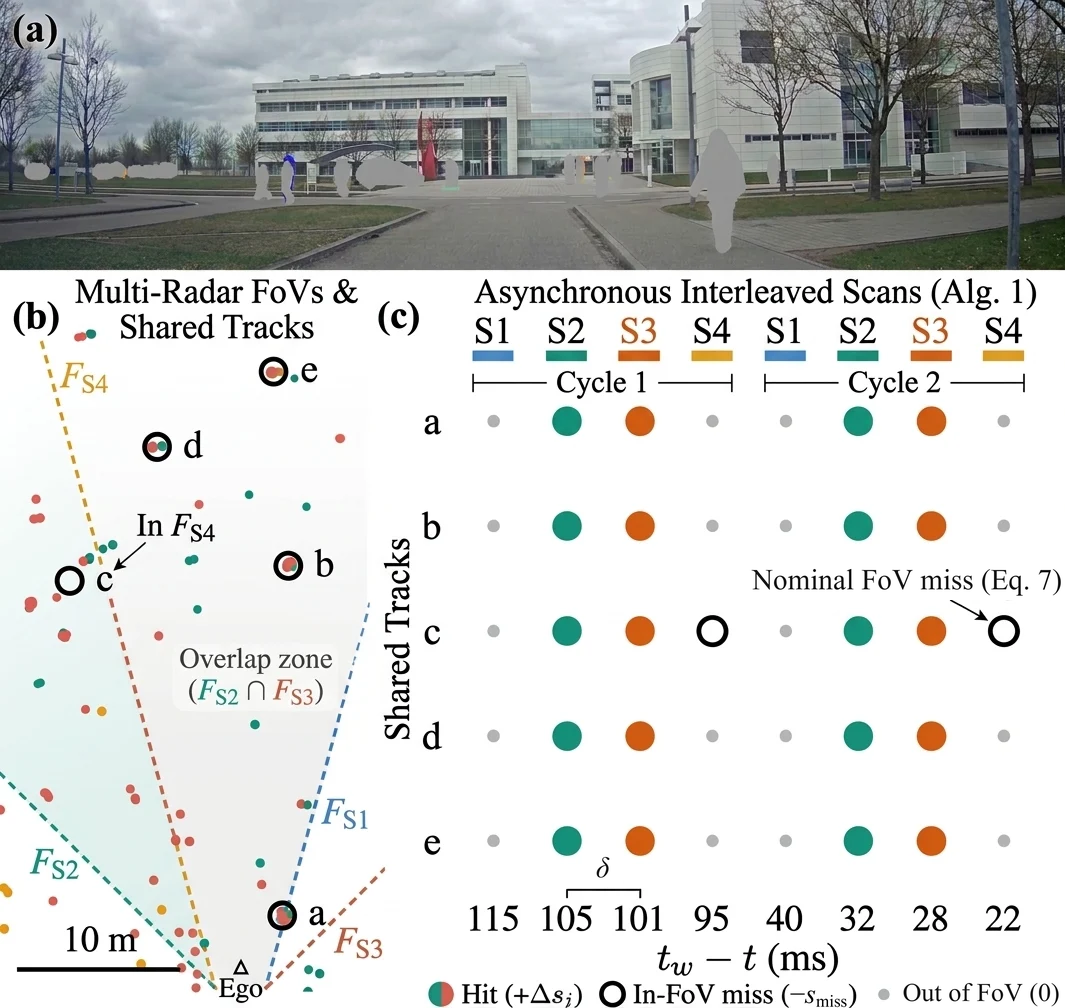}
	\caption{Asynchronous fusion (Algorithm~\ref{alg:fusion}). (a) Camera view. (b) Returns and tracks a--e within nominal FoVs. (c) Interleaved scans and visibility-conditioned scores before window closure.}
	\label{fig:fusion_example}
\end{figure}

Figure~\ref{fig:fusion_example}(c) shows how the scores in Algorithm~\ref{alg:fusion} change before window closure at $t_w=t_0+(w+1)\Delta$.
\subsection{Shared-Hypothesis-Driven Point-Level Instance Segmentation}
\label{sec:pointoutput}
All live hypotheses supply identities to associated returns, weak returns, and returns from unassigned detections. To accommodate reflections from extended objects, we define a heading-aligned gate for track $j$ as
\begin{equation}
	\mathcal{G}_j=\big\{\mathbf{p}:\ \big|\mathbf{Q}(\psi_j)^\top(\mathbf{p}-\hat{\mathbf{p}}_j)\big|\le[g_\mathrm{l},g_\mathrm{w}]^\top\big\},
	\label{eq:gate}
\end{equation}
where the inequality applies elementwise. The half-extent along direction $q\in\{\mathrm{l},\mathrm{w}\}$ is $g_q=\min(G_q+H_qe_{q,j},\bar g_q)$, with offset $G_q$, extent weight $H_q$, and cap $\bar g_q$. Below speed $v_\mathrm{iso}$, heading estimates are less reliable, so we use a disk of radius $g_\mathrm{iso}=\min(G_\mathrm{iso}+H_\mathrm{iso}\max(e_{\mathrm{l},j},e_{\mathrm{w},j}),\bar g_\mathrm{iso})$, with the corresponding offset, weight, and cap.

Tentative hypotheses supply identities from their first update. We test weak returns individually if $\tau_\mathrm{weak}\le\rho_i<\tau$ and $|\tilde v_i|\ge v_\mathrm{weak}$, where $\tau_\mathrm{weak}$ and $v_\mathrm{weak}$ are the minimum moving probability and radial speed for this pass. For each unassigned detection, we use its centroid, line of sight, and median radial velocity. All member returns inherit the selected identity.

Let $\mathcal{C}_i$ contain live hypotheses whose gates cover item $i$ (weak return or unassigned detection) at $\mathbf{p}_i$. Its Doppler-consistent subset is
\begin{subequations}\label{eq:dop}
	\begin{align}
		\mathcal{D}_i&=\big\{j\in\mathcal{C}_i:\ \big|\tilde v_i-\mathbf{u}_i^\top\hat{\mathbf{v}}_j\big|\le\beta_{ij}\big\},\label{eq:dop-set}\\
		\beta_{ij}&=\max\!\Big(c_\mathrm{D}\sqrt{\mathbf{u}_i^\top\mathbf{P}_{v,j}\mathbf{u}_i+\sigma_{v,i}^2},\,\beta_\mathrm{min}\Big),
		\label{eq:dop-threshold}
	\end{align}
\end{subequations}
where $\mathbf{P}_{v,j}$ is the velocity covariance. The radial-velocity spread $\sigma_{v,i}$ equals $\sigma_{v,d}$ for detections and $\sigma_\mathrm{weak}$ for weak returns. The factor $c_\mathrm{D}$ scales the predicted residual spread, and $\beta_\mathrm{min}$ sets a floor on the Doppler tolerance. For $\mathcal{C}_i\neq\emptyset$, we select
\begin{equation}
	j^\ast(i)=
	\begin{cases}
		\operatorname*{arg\,min}_{j\in\mathcal{D}_i}\lVert\mathbf{p}_i-\hat{\mathbf{p}}_j\rVert_2, & \mathcal{D}_i\neq\emptyset,\\
		\operatorname*{arg\,min}_{j\in\mathcal{C}_i}\lVert\mathbf{p}_i-\hat{\mathbf{p}}_j\rVert_2, & \text{otherwise}.
	\end{cases}
	\label{eq:claim}
\end{equation}
Doppler preference helps resolve overlaps between gates. If no candidate satisfies the Doppler criterion, the nearest gated track supplies the label. Most claimed returns occupy a single gate, and removing Doppler preference has little effect on the overall segmentation score.

At closure, $\mathcal{P}_w$ contains tracks eligible for reporting that were updated within the preceding $T_\mathrm{fresh}$, before false-track screening. The proximity pass tests remaining unlabeled returns with moving probability $\rho_i\ge\tau_\mathrm{prox}$ and radial speed $|\tilde v_i|\ge v_\mathrm{prox}$, using the distance limit $d_\mathrm{prox}$ and Doppler tolerance $\beta_\mathrm{prox}$. The assignment is
\begin{equation}
	\begin{aligned}
		j_{\mathrm{close}}^\ast(i)
		&=\operatorname*{arg\,min}_{j\in\mathcal{P}_w}
		\lVert\mathbf{p}_i-\hat{\mathbf{p}}_j(t_i)\rVert_2\\
		&\text{subject to}\quad
		\lVert\mathbf{p}_i-\hat{\mathbf{p}}_j(t_i)\rVert_2\le d_\mathrm{prox},\\
		&\hphantom{\text{subject to}\quad}
		\lvert\tilde v_i-\mathbf{u}_i^\top\hat{\mathbf{v}}_j(t_i)\rvert
		\le\beta_\mathrm{prox}.
	\end{aligned}
	\label{eq:closelabel}
\end{equation}
We evaluate the track position $\hat{\mathbf{p}}_j(t_i)$ and velocity $\hat{\mathbf{v}}_j(t_i)$ at return time $t_i$. A return inherits the selected track identity if a feasible match exists. After a merge, buffered labels use the retained identity. For returns still unassigned, the semantic threshold $\tau_\mathrm{sem}$ distinguishes $\lambda_\mathrm{u}$ from $\lambda_\mathrm{st}$. Labeling reads the track states and scores without modifying the tracking recursion.

\begin{algorithm}[H]
	\caption{Hypothesis-driven instance labeling}
	\label{alg:labels}
	\footnotesize
	\begin{algorithmic}[1]
		\Require Scan returns, detections, live hypotheses, and window snapshots
		\Ensure Instance or semantic label $\lambda_i$ for each return
		\Statex \textit{Scan-level identity assignment}
		\State Buffer constituent returns using the identities of updated or newly initiated hypotheses
		\ForAll{unassociated detections and eligible weak returns}
		\State Construct $\mathcal{C}_i$ via \eqref{eq:gate} and $\mathcal{D}_i$ via \eqref{eq:dop}
		\If{$\mathcal{C}_i\neq\emptyset$}
		\State Buffer the returns of item $i$ under $\ell_{j^\ast(i)}$ using \eqref{eq:claim}
		\EndIf
		\EndFor
		\Statex \textit{Window-level label finalization}
		\State Assign identities to member and claimed returns of reporting-eligible tracks before false-track screening
		\State Recover remaining eligible returns via \eqref{eq:closelabel}
		\State Assign retained identities to remaining buffered returns associated with tentative or withheld hypotheses
		\State Label unresolved returns $\lambda_\mathrm{u}$ if $\rho_i\ge\tau_\mathrm{sem}$ and $\lambda_\mathrm{st}$ otherwise
	\end{algorithmic}
\end{algorithm}

\begin{figure}[!t]
	\centering
	\includegraphics[width=1.00\columnwidth]{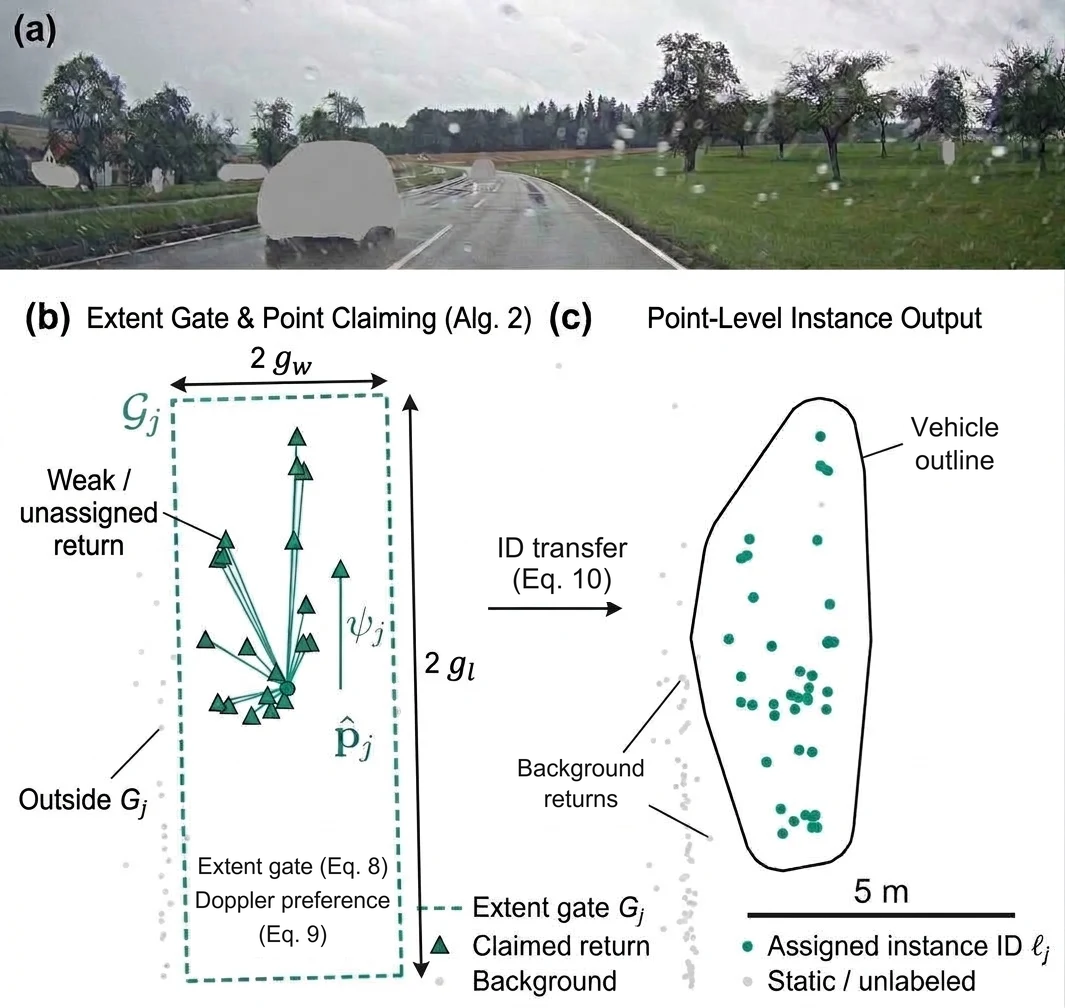}
	\caption{Hypothesis-driven labeling (Algorithm~\ref{alg:labels}). (a) Camera view. (b) Extent gate \eqref{eq:gate} and Doppler preference \eqref{eq:dop}. (c) Labels from \eqref{eq:claim}, with teal for shared identity $\ell_j$ and gray for static or unassigned returns. The vehicle outline is schematic.}
	\label{fig:claim_example}
\end{figure}

Algorithm~\ref{alg:labels} summarizes labeling at scan time and window closure. Figure~\ref{fig:claim_example} shows the resulting vehicle instance, and Fig.~\ref{fig:method}(c) shows how Doppler resolves an ambiguous assignment in a recorded scan.
\subsection{Identity-Preserving Hypothesis Management and Selective Reporting}
\label{sec:lifecycle}
\emph{Fragment reconciliation.} Isolated singletons and partial clusters can initiate competing identities for one object. We use the joint gate $\mathcal{B}_{jd}$ in \eqref{eq:pairgate-feasible} and Doppler threshold $\beta_{jd}$ from \eqref{eq:dop-threshold} to define reassociation, tentative birth, and time-constrained merging.
\begin{subequations}\label{eq:repair}
	\begin{align}
		&\begin{aligned}
			d\to j\ \text{if}\ &\big(\mathbf{p}_d\in\mathcal{G}_j\vee\mathcal{B}_{jd}\big)\\[-2pt]
			&{}\wedge |v_d-\mathbf{u}_d^\top\hat{\mathbf{v}}_j|\le\beta_{jd},
		\end{aligned}\label{eq:repair-singleton}\\
		&|v_d|\ge v_{\min,d}\ \text{for tentative birth},\label{eq:repair-birth}\\
		&\begin{aligned}
			&\lVert\hat{\mathbf{v}}_j-\hat{\mathbf{v}}_{j'}\rVert_2\le v_\mathrm{m}\\[-2pt]
			&{}\wedge\big(\hat{\mathbf{p}}_{j'}\in\mathcal{M}_j\vee\hat{\mathbf{p}}_j\in\mathcal{M}_{j'}\big)
			\ \text{for at least}\ T^\mathrm{m}.
		\end{aligned}\label{eq:repair-merge}
	\end{align}
\end{subequations}
Rule \eqref{eq:repair-singleton} assigns each unassociated singleton to the nearest eligible track for one pooled update per track. The minimum radial speed $v_{\min,d}$ for tentative birth is $v_\mathrm{birth}^\mathrm{sgl}$ for singletons and $v_\mathrm{birth}^\mathrm{cl}$ for clusters. The merge gate $\mathcal{M}_j$ combines \eqref{eq:gate}, with half-extents $g_\mathrm{l}^\mathrm{m}$ and $g_\mathrm{w}^\mathrm{m}$, and a disk of radius $R_\mathrm{m}$. Rule \eqref{eq:repair-merge} requires proximity and a velocity difference no greater than $v_\mathrm{m}$ over duration $T^\mathrm{m}$. We set $T^\mathrm{m}$ to $T_\mathrm{tent}^\mathrm{m}$ if either hypothesis is tentative and to $T_\mathrm{conf}^\mathrm{m}$ otherwise. The duration requirement limits false merges when objects pass briefly. Reconciliation retains the prioritized identity and transfers the buffered returns.

\emph{Detection-probability-aware survival.} We score survival with $\bar s_j$ and reporting with $s_j$. Confirmation requires $\bar s_j\ge s_\mathrm{conf}$ and at least $n_\mathrm{conf}$ motion-consistent hits. We delete a track if $\bar s_j<s_\mathrm{del}$ or if the time since its last hit exceeds $T^\mathrm{del}$. This duration is $T_\mathrm{conf}^\mathrm{del}$ for a confirmed track and $T_\mathrm{tent}^\mathrm{del}$ for a tentative track. Both scores use the hit term in \eqref{eq:score} with kinematic penalties. A miss updates the scores as
\begin{subequations}\label{eq:miss}
	\begin{align}
		\Delta\bar s_j&=\kappa\ln\!\big(1-\min(P_{D,r_k}(\hat{\mathbf{p}}_j),\,P_D^\mathrm{cap})\big),
		\label{eq:survival}\\
		\Delta s_j&=-s_\mathrm{miss}\,\mathbb{I}\!\left[
		\hat{\mathbf{p}}_j\in\mathcal{F}_{r_k}
		\land P_{D,r_k}(\hat{\mathbf{p}}_j)\ge P_D^\mathrm{gate}\right],
		\label{eq:reportmiss}
	\end{align}
\end{subequations}
where $\kappa$ scales the survival penalty, $P_D^\mathrm{cap}$ caps the detection probability in the survival update, and $P_D^\mathrm{gate}$ is the reporting miss threshold. We estimate $P_{D,r}(\mathbf{p})$ on the fitting set for each radar using range-bin width $\Delta_R$ and bearing-bin width $\Delta_\theta$.

Equation~\eqref{eq:survival} scales the logarithm of the Bernoulli miss probability $1-P_{D,r_k}(\hat{\mathbf{p}}_j)$. Misses reduce the survival score more in well-covered regions, allowing hypotheses to persist through gaps in weak coverage. When the cap is inactive, the nominal in-FoV penalty in \eqref{eq:score} corresponds to $P_D^\mathrm{nom}=1-\exp(-s_\mathrm{miss}/\kappa)$. The zero penalty outside $\mathcal{F}_r$ corresponds to zero detection probability. A reporting miss incurs a penalty only where nominal visibility and sufficient detection probability coincide.

\emph{Selective reporting.} Initial and renewed reporting use the same reporting-score and hit thresholds. The scores are capped at $s_\mathrm{max}$. On a miss, a reporting score below $s_\mathrm{off}$ withdraws the track and resets the score to $s_\mathrm{reset}$. A gradient-boosted classifier trained on the fitting set estimates false-track probability $c_{j,w}=f_\mathrm{FT}(\boldsymbol{\eta}_{j,w})$ from $N_\mathrm{feat}$ causal track-history features $\boldsymbol{\eta}_{j,w}$. The object list is
\begin{equation}
	\hat{\mathcal{X}}_w=\{(\ell_j,\hat{\mathbf{x}}_j):j\in\mathcal{P}_w,\ c_{j,w}<\gamma\},
	\label{eq:objout}
\end{equation}
where $\gamma$ is the false-track acceptance threshold. Surviving hypotheses can still label returns when reporting eligibility lapses or false-track screening fails (Fig.~\ref{fig:overview}(d)).

\begin{figure}[!t]
	\centering
	\includegraphics[width=0.93\columnwidth]{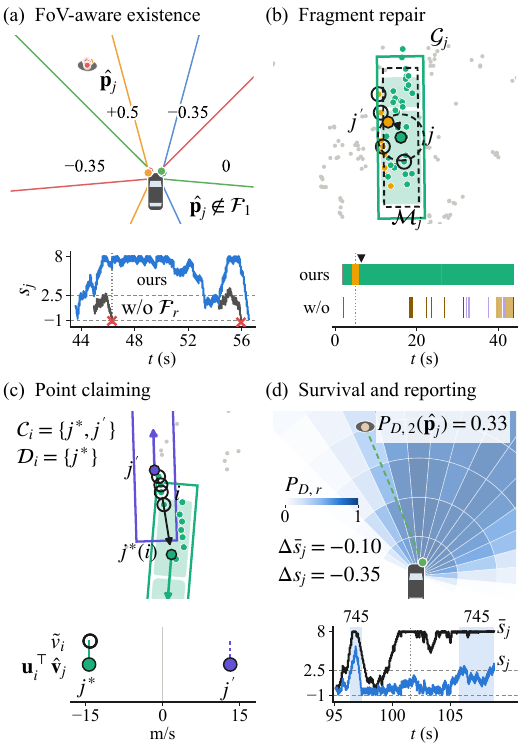}
	\caption{Recorded fusion and lifecycle decisions. (a) Per-radar score updates \eqref{eq:score}. (b) Fragment reconciliation \eqref{eq:repair-merge}, with rings for singletons and $\blacktriangledown$ for a merge. (c) Doppler disambiguation \eqref{eq:dop}--\eqref{eq:claim}. (d) Detection probability and scores during reporting withdrawal and renewal in the survival-separated variant. Shading marks reporting intervals. Dotted markers locate the upper views.}
	\label{fig:method}
\end{figure}

The single-score configuration uses $\bar s_j\equiv s_j$ and classifier threshold $\gamma_\mathrm{base}$. The survival-separated configuration uses \eqref{eq:survival} and retains both the nominal reporting penalty from \eqref{eq:score} (Fig.~\ref{fig:method}(d)) and the same classifier threshold. The complete system uses the reporting miss gate in \eqref{eq:reportmiss} and classifier threshold $\gamma_\mathrm{full}$.

\begin{algorithm}[H]
	\caption{Identity maintenance and selective reporting}
	\label{alg:lifecycle}
	\footnotesize
	\begin{algorithmic}[1]
		\Require Scan associations, unassociated detections, detection probability $P_{D,r}$, and classifier $f_\mathrm{FT}$
		\Ensure Surviving hypotheses and reporting eligibility
		\ForAll{existing hypotheses before track initiation}
		\If{a successful measurement update occurs}
		\State Accumulate the hit evidence in \eqref{eq:score} in both scores, subject to kinematic penalties
		\State Cap both scores at $s_\mathrm{max}$ and update $\mathcal{R}_j$
		\State Evaluate survival confirmation and reporting eligibility using their respective score and hit criteria
		\Else
		\State Update $\bar s_j$ via \eqref{eq:survival} and $s_j$ via \eqref{eq:reportmiss}
		\If{$s_j<s_\mathrm{off}$}
		\State Withdraw object reporting and reset $s_j\gets s_\mathrm{reset}$
		\EndIf
		\EndIf
		\If{$\bar s_j<s_\mathrm{del}$ or the deletion time limit is exceeded}
		\State Terminate the hypothesis
		\EndIf
		\EndFor
		\State Initiate eligible hypotheses according to \eqref{eq:repair-birth}
		\State Buffer return identities using the scan-level procedure in Algorithm~\ref{alg:labels}
		\State Reconcile persistent fragments via \eqref{eq:repair-merge} and consolidate buffered returns
		\Statex \textit{At window closure}
		\State Apply reporting eligibility and temporal freshness criteria
		\State Generate the screened object list using \eqref{eq:objout}
	\end{algorithmic}
\end{algorithm}

Algorithm~\ref{alg:lifecycle} summarizes the complete lifecycle. Figure~\ref{fig:method} shows its decisions alongside fusion and labeling.

% ---------------------------------------------------------------------------
\section{Experimental Results}
\label{sec:results}
\emph{Data and protocol.} RadarScenes~\cite{schumann2021radarscenes} (\href{https://creativecommons.org/licenses/by-nc-sa/4.0/}{CC BY-NC-SA 4.0}) provides 158 four-radar sequences (258 min) with return class labels and moving-object identities. Following Radar Tracker~\cite{zeller2024radartracker}, we split them into 130 training ($\mathcal{S}_{\mathrm{train}}$), 6 validation ($\mathcal{S}_{\mathrm{val}}$), and 22 test ($\mathcal{S}_{\mathrm{test}}$, 34 min, \num{110044} scans) sequences. Two-fold out-of-fold predictions on 119 training sequences ($\mathcal{S}_{\mathrm{fit}}$) guide design and tuning, while the remaining 11 ($\mathcal{S}_{\mathrm{conf}}$) support selection and verification; the final point networks are retrained on all 130 training sequences. $\mathcal{S}_{\mathrm{val}}$ informed an early cluster-absorption choice, and $\mathcal{S}_{\mathrm{test}}$ was evaluated during development but excluded from parameter selection. Point-level benchmarks use $\mathcal{S}_{\mathrm{test}}$, whereas object-level results, diagnostics, and ablations pool $\mathcal{S}_{\mathrm{val}} \cup \mathcal{S}_{\mathrm{test}}$ (28 sequences), with test-only multiple-object tracking accuracy (MOTA) and identity F1 (IDF1) also reported. On four test sequences, scan-by-scan replay with inference reproduces batch outputs at 16--21 ms median per-scan runtime (Python, GTX 1060). TruckScenes~\cite{fent2024truckscenes} assesses cross-platform transfer.

\phantomsection\label{sec:settings}
\emph{Implementation settings.} RadarScenes uses $N_{\mathrm{R}} = 4$ radars at azimuths $(\phi_r)_{r\in\mathcal{R}} = (-85^\circ, -25^\circ, 25^\circ, 85^\circ)$ (S1--S4), with $\bar{\delta}_{\mathrm{rad}} = 74$ ms, $\bar{\delta}_{\mathrm{scan}} = 18.5$ ms, $\Delta = 200$ ms, $\alpha_{\mathrm{F}} = 70^\circ$, $R_{\mathrm{F}} = 100$ m, $\lambda_{\mathrm{st}} = 0$, and $\lambda_{\mathrm{u}} = \star$. \emph{Detection and fusion:} $N_{\mathrm{net}} = 2$, $\tau = 0.5$, $\epsilon = 1.5$ m, $N_{\mathrm{m}} = 3$, $A_{\mathrm{l}} = A_{\mathrm{w}} = 0.3$ m, $(B_{\mathrm{l}}, B_{\mathrm{w}}) = (0.3, 0.2)$, $\zeta_{\mathrm{a}} = 16.27$, $d_{\mathrm{a}} = 10$ m, $s_{\mathrm{hit}} = 1$, $s_{\mathrm{sgl}} = s_{\mathrm{new}} = 0.5$, and $s_{\mathrm{miss}} = 0.35$. \emph{Return labeling:} $(G_{\mathrm{l}}, G_{\mathrm{w}}, G_{\mathrm{iso}}) = (4, 1.5, 1.5)$ m, $H_{\mathrm{l}} = H_{\mathrm{w}} = H_{\mathrm{iso}} = 0.5$, $(\bar{g}_{\mathrm{l}}, \bar{g}_{\mathrm{w}}, \bar{g}_{\mathrm{iso}}) = (7, 2, 3)$ m, $v_{\mathrm{iso}} = 1$ m/s, $(\tau_{\mathrm{weak}}, \tau_{\mathrm{prox}}, \tau_{\mathrm{sem}}) = (0.1, 0.3, 0.9)$, $v_{\mathrm{weak}} = v_{\mathrm{prox}} = 0.3$ m/s, $c_{\mathrm{D}} = 3$, $\sigma_{\mathrm{weak}} = 0.5$ m/s, $\beta_{\min} = \beta_{\mathrm{prox}} = 0.6$ m/s, $T_{\mathrm{fresh}} = 0.4$ s, and $d_{\mathrm{prox}} = 2.5$ m. \mbox{\emph{Track lifecycle and screening:}} $v_{\mathrm{birth}}^{\mathrm{sgl}} = 0.6$ m/s, $v_{\mathrm{birth}}^{\mathrm{cl}} = 0.4$ m/s, $(g_{\mathrm{l}}^{\mathrm{m}}, g_{\mathrm{w}}^{\mathrm{m}}) = (6, 1.5)$ m, $R_{\mathrm{m}} = 2$ m, $v_{\mathrm{m}} = 1$ m/s, $(T_{\mathrm{conf}}^{\mathrm{m}}, T_{\mathrm{tent}}^{\mathrm{m}}) = (0.4, 0.15)$ s, $(T_{\mathrm{conf}}^{\mathrm{del}}, T_{\mathrm{tent}}^{\mathrm{del}}) = (1, 0.35)$ s, $s_{\mathrm{conf}} = 2.5$, $n_{\mathrm{conf}} = 3$, $s_{\mathrm{del}} = s_{\mathrm{off}} = -1$, $s_{\mathrm{reset}} = 0$, $s_{\max} = 8$; detection-probability bins $\Delta_R = 10$ m, $\Delta_\theta = 10^\circ$, $\kappa = 0.25$, $P_D^{\mathrm{cap}} = 0.95$, $P_D^{\mathrm{gate}} = 0.5$ ($P_D^{\mathrm{nom}} \approx 0.75$); classifier $N_{\mathrm{feat}} = 33$, $\gamma_{\mathrm{base}} = 0.5$, and $\gamma_{\mathrm{full}} = 0.3$.

\phantomsection\label{sec:baselines}
\emph{Baselines.} We compare against published results for Radar Tracker and its CenterPoint-style and AB3DMOT-style baselines on the same split~\cite{zeller2024radartracker}, plus ModTrack~\cite{iyer2026modtrack} for context (its scene-averaged score is unverified on our 22-sequence split). With matched detections, we evaluate centralized GNN-CV, a FoV-aware labeled GM-PHD filter~\cite{vo2006gmphd,panta2009data,ristic2012adaptive}, and an extended-object PMBM (GGIW) filter~\cite{granstrom2020pmbm} partitioning the same front-end moving returns; all three label returns from reported tracks via the Algorithm~\ref{alg:labels} proximity rule and are tuned by IDF1 on $\mathcal{S}_{\mathrm{fit}}$. We also pair shared or per-radar front ends with centralized or track-to-track (T2T) fusion~\cite{aeberhard2012track} (independent per-radar tracking/screening fused via $\chi^2$ association and information weighting), alongside a single-radar baseline and a clustering + clutter-filtering front end.

\emph{Point-level metrics.} We apply LiDAR Segmentation and Tracking Quality (LSTQ)~\cite{aygun2021panoptic} to radar returns. Let $o \in \mathcal{O}$ and $h \in \mathcal{H}$ denote ground-truth and predicted instances (sets of returns pooled across scans, excluding ignored classes):
\begin{equation}
	\begin{aligned}
		\mathrm{LSTQ}&=\sqrt{S_\mathrm{cls}S_\mathrm{assoc}},\\
		S_\mathrm{assoc}&=\frac{1}{|\mathcal{O}|}\sum_{o\in\mathcal{O}}
		\frac{1}{|o|}\sum_{h\in\mathcal{H}}\frac{|o\cap h|^2}{|o\cup h|},
	\end{aligned}
	\label{eq:lstq}
\end{equation}
where $S_{\mathrm{cls}} = \frac{1}{2}(\mathrm{IoU}_{\mathrm{st}} + \mathrm{IoU}_{\mathrm{mov}})$ separates motion classification from identity association (all moving predictions contribute to $\mathrm{IoU}_{\mathrm{mov}}$ regardless of instance label).

\emph{Object-level metrics.} In window $w$, ground-truth object $o$ with $n_{o,w} \ge 2$ returns is represented by centroid $\mathbf{c}_{o,w}$ (single-return objects define don't-care regions). Track $j$, evaluated at the mean return time, can match $o$ if
\begin{equation}
	\lVert\hat{\mathbf{p}}_j-\mathbf{c}_{o,w}\rVert_2
	\le\max(\SI{3}{m},\ 0.5L_{o,w}+\SI{1}{m}),
	\label{eq:match}
\end{equation}
where $L_{o,w}$ is the return bounding-box diagonal. Following CLEAR MOT~\cite{bernardin2008clear}, valid correspondences are retained and remaining matches are solved via the Hungarian algorithm. Using ground-truth windows $\mathrm{GT}$, misses $\mathrm{FN}$, false positives $\mathrm{FP}$, identity switches $\mathrm{IDSW}$, predictions outside don't-care regions $\mathrm{H}$, and globally matched true positives $\mathrm{IDTP}$~\cite{ristani2016performance}, we compute $\mathrm{MOTA} = 1 - (\mathrm{FN} + \mathrm{FP} + \mathrm{IDSW})/\mathrm{GT}$, $\mathrm{IDF1} = 2\,\mathrm{IDTP}/(\mathrm{GT} + \mathrm{H})$, and higher order tracking accuracy (HOTA)~\cite{luiten2021hota} with similarity $\max(0, 1 - \tilde{d}_{oj})$, where $\tilde{d}_{oj}$ is the distance in \eqref{eq:match} normalized by its threshold. False positives within an extent-normalized 4 m of a matched object are duplicates; others are ghosts. IDSW, ghosts, and duplicates are reported per 100 ground-truth windows. A handover is a stable change in the dominant contributing radar, retaining identity if the same track matches before and after.

\emph{Statistics.} Across $B = \num{10000}$ paired sequence-level bootstrap resamples~\cite{efron1993bootstrap}, we pool metric counters to recompute difference $d$, obtain 95\% percentile confidence intervals, and compute two-sided $p = \min\{1, \max\{2\min[P^\ast(d \le 0), P^\ast(d \ge 0)], 1/(B+1)\}\}$ with Holm--Bonferroni correction~\cite{holm1979simple} over 57 tests (19 ablations $\times$ 3 metrics).

\begin{table}[!t]
	\centering
	\caption{Point-level results on 22 RadarScenes test sequences. D and P mark shared detections and labeling rules, respectively. T2T denotes track-to-track fusion, and a dash marks an unreported result. $S_\mathrm{cls}$, $S_\mathrm{assoc}$, and $\mathrm{IoU}_\mathrm{mov}$ denote classification, association, and moving-return IoU. GNN-CV, GM-PHD, and PMBM use \hyperref[sec:baselines]{proximity labeling}. The final row adds $P_D$-gated reporting with $\gamma=0.3$.}
	\label{tab:point}
	\footnotesize
	\setlength{\tabcolsep}{3pt}
	\begin{tabular}{@{}lcccc@{}}
		\toprule
		Method & \mbox{LSTQ$\uparrow$} & \mbox{$S_\mathrm{cls}\uparrow$} & \mbox{$S_\mathrm{assoc}\uparrow$} & \mbox{$\mathrm{IoU}_\mathrm{mov}\uparrow$}\\
		\midrule
		\multicolumn{5}{@{}l}{\emph{Published results on the same split \cite{zeller2024radartracker}}}\\
		AB3DMOT-style \cite{weng2020ab3dmot} & 0.424 & 0.927 & 0.194 & --\\
		CenterPoint-style \cite{yin2021centerpoint} & 0.593 & 0.927 & 0.380 & --\\
		Radar Tracker & 0.668 & 0.927 & 0.482 & --\\
		\midrule
		\multicolumn{5}{@{}l}{\emph{Published, protocol comparability unverified \cite{iyer2026modtrack}}}\\
		ModTrack & 0.421 & 0.700 & 0.269 & --\\
		\midrule
		\multicolumn{5}{@{}l}{\emph{Controlled baseline comparisons}}\\
		GNN-CV\textsuperscript{D} & 0.615 & 0.928 & 0.407 & 0.861\\
		GM-PHD\textsuperscript{D} & 0.663 & 0.926 & 0.475 & 0.857\\
		PMBM (GGIW) & 0.604 & \textbf{0.929} & 0.393 & \textbf{0.863}\\
		T2T, shared front end\textsuperscript{D,P} & 0.678 & 0.916 & 0.502 & 0.839\\
		T2T, per-radar front end\textsuperscript{P} & 0.679 & 0.908 & 0.508 & 0.824\\
		Ours, clustering + clutter filter\textsuperscript{P} & 0.630 & 0.895 & 0.443 & 0.798\\
		Ours, per-radar front end\textsuperscript{P} & 0.705 & 0.912 & 0.545 & 0.831\\
		Best single radar (S3)\textsuperscript{P} & 0.336 & 0.686 & 0.165 & 0.395\\
		\midrule
		\multicolumn{5}{@{}l}{\emph{Proposed framework and progressive enhancements}}\\
		Ours (single-score) & 0.708 & 0.918 & 0.546 & 0.843\\
		\quad + Decoupled survival & \textbf{0.724} & 0.918 & \textbf{0.571} & 0.842\\
		\quad + \mbox{$P_D$-gated reporting, $\gamma=0.3$} & \textbf{0.724} & 0.918 & \textbf{0.571} & 0.842\\
		\bottomrule
	\end{tabular}
\end{table}

\begin{table*}[!t]
	\centering
	\caption{Object tracking on the pooled RadarScenes validation and test splits (28 sequences, \num{45626} object windows) and on test alone (22 sequences). Brackets give 95\% sequence-bootstrap intervals. IDSW, ghosts, and duplicates (Dupl.) are counts per 100 ground-truth object windows. Track-to-track variants screen local tracks. The final rows add survival separation and $P_D$-gated reporting with $\gamma=0.3$ (Section~\ref{sec:lifecycle}).}
	\label{tab:objects}
	\footnotesize
	\setlength{\tabcolsep}{3.2pt}
	\begin{tabular}{@{}lccccccccc@{}}
		\toprule
		& \multicolumn{7}{c}{Validation + test (28 sequences)} & \multicolumn{2}{c}{Test (22 sequences)}\\
		\cmidrule(lr){2-8}\cmidrule(l){9-10}
		Method & MOTA$\uparrow$ & IDF1$\uparrow$ & HOTA$\uparrow$ & IDSW$\downarrow$ & Recall$\uparrow$ & Ghost$\downarrow$ & Dupl.$\downarrow$ & MOTA$\uparrow$ & IDF1$\uparrow$\\
		\midrule
		Best single radar (S3) & 0.489 [0.437, 0.538] & 0.613 [0.559, 0.665] & 0.486 & \textbf{0.33} & 0.539 & \textbf{3.9} & \textbf{0.8} & 0.486 & 0.604\\
		Track-to-track, per-radar front end & 0.584 [0.528, 0.636] & 0.722 [0.689, 0.754] & 0.596 & 1.14 & 0.810 & 12.0 & 9.5 & 0.597 & 0.722\\
		Track-to-track, shared front end & 0.609 [0.562, 0.658] & 0.729 [0.702, 0.760] & 0.599 & 1.07 & 0.807 & 9.4 & 9.4 & 0.615 & 0.723\\
		GNN-CV, shared front end & 0.568 [0.512, 0.625] & 0.689 [0.660, 0.720] & 0.565 & 0.94 & 0.799 & 9.8 & 12.3 & 0.583 & 0.688\\
		GM-PHD, shared front end & 0.163 [$-$0.106, 0.374] & 0.539 [0.488, 0.590] & 0.497 & 2.40 & \textbf{0.854} & 52.2 & 14.5 & 0.159 & 0.535\\
		PMBM (GGIW), shared front end & 0.396 [0.192, 0.555] & 0.585 [0.536, 0.638] & 0.544 & 1.15 & 0.760 & 29.2 & 6.0 & 0.383 & 0.585\\
		Ours, clustering + clutter filter & 0.664 [0.627, 0.700] & 0.728 [0.684, 0.769] & 0.602 & 0.50 & 0.726 & 4.1 & 1.6 & 0.661 & 0.720\\
		Ours, per-radar front end & 0.681 [0.640, 0.717] & 0.754 [0.713, 0.789] & 0.628 & 0.45 & 0.784 & 8.2 & 1.7 & 0.678 & 0.745\\
		\midrule
		Ours (single-score) & 0.691 [0.650, 0.730] & 0.759 [0.721, 0.794] & 0.630 & 0.43 & 0.782 & 6.5 & 2.1 & 0.685 & 0.749\\
		\quad + Decoupled survival & 0.691 [0.649, 0.729] & 0.767 [0.729, 0.801] & 0.632 & 0.37 & 0.781 & 6.5 & 2.1 & 0.687 & 0.758\\
		\quad + \mbox{$P_D$-gated reporting, $\gamma=0.3$} & \textbf{0.702 [0.655, 0.742]} & \textbf{0.773 [0.733, 0.807]} & \textbf{0.640} & 0.39 & 0.785 & 6.4 & 1.5 & \textbf{0.698} & \textbf{0.764}\\
		\bottomrule
	\end{tabular}
\end{table*}
\begin{table}[!t]
	\centering
	\caption{Single-factor ablations on 28 sequences. $\Delta$ is the single-score dual-output metric minus the ablated metric. Alg. identifies the affected algorithm, with a dash for the front end. An asterisk indicates significance after Holm--Bonferroni correction over 57 tests. n/a marks metrics unaffected by design. Differences below 0.0005 in magnitude use four decimals.}
	\label{tab:ablation}
	\footnotesize
	\setlength{\tabcolsep}{3pt}
	\begin{tabular}{@{}lcccc@{}}
		\toprule
		Removed or replaced component & \mbox{$\Delta$MOTA} & \mbox{$\Delta$IDF1} & \mbox{$\Delta$LSTQ} & Alg.\\
		\midrule
		Four radars $\rightarrow$ best single radar & 0.202\textsuperscript{*} & 0.146\textsuperscript{*} & 0.372\textsuperscript{*} & 1\\
		FoV-aware existence evidence & 0.101\textsuperscript{*} & 0.087\textsuperscript{*} & 0.090\textsuperscript{*} & 1\\
		Doppler measurement & 0.041 & 0.031 & 0.030\textsuperscript{*} & 1\\
		IMM $\rightarrow$ single CV filter & 0.001 & 0.014 & 0.007\textsuperscript{*} & 1\\
		\midrule
		Tentative-hypothesis labeling & n/a & n/a & 0.066\textsuperscript{*} & 2\\
		Hypothesis-driven return association & n/a & n/a & 0.030\textsuperscript{*} & 2\\
		\midrule
		Fragment reconciliation & 0.116\textsuperscript{*} & 0.096\textsuperscript{*} & 0.101\textsuperscript{*} & 3\\
		False-track classifier & 0.059\textsuperscript{*} & 0.020\textsuperscript{*} & n/a & 3\\
		\midrule
		Learned detection front end & 0.027 & 0.032\textsuperscript{*} & 0.080\textsuperscript{*} & --\\
		Centroid-offset voting & 0.022\textsuperscript{*} & 0.009\textsuperscript{*} & 0.012\textsuperscript{*} & --\\
		Two networks $\rightarrow$ one & 0.0004 & 0.002 & 0.004 & --\\
		\bottomrule
	\end{tabular}
\end{table}
\begin{figure}[!b]
	\centering
	\includegraphics[width=0.91\columnwidth]{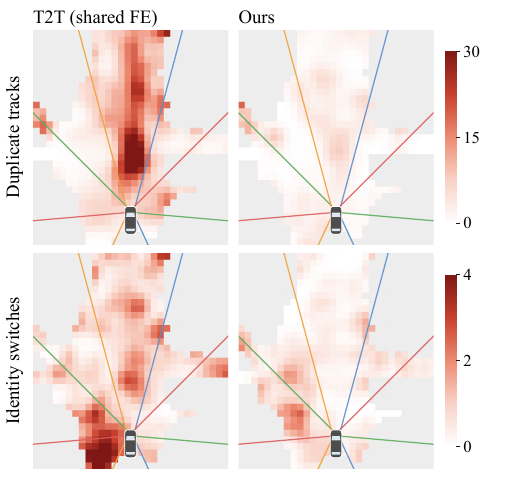}
	\caption{Tracking errors under matched detections on 28 sequences. Duplicates (top) and identity switches (bottom) are shown per 100 object windows in smoothed \SI{2}{m} ego-frame cells. Gray marks insufficient support, and lines indicate nominal FoVs.}
	\label{fig:errmap}
\end{figure}
\subsection{Object-Level Tracking and Asynchronous Fusion}
\label{sec:results_objects}
\label{sec:results_sota}
Under matched detections, single-score centralized fusion improves MOTA by 0.083 ($[0.044,0.121]$) and IDF1 by 0.030 ($[0.007,0.051]$) over T2T fusion, cutting duplicates from 9.4 to 2.1 and identity switches from 1.07 to 0.43 per 100 windows (Table~\ref{tab:objects}). The MOTA gain persists with per-radar front ends (0.097, $[0.059,0.138]$) and over tuned GNN-CV, GM-PHD, and PMBM. Even after retuning T2T gates and local confirmation over 32 settings on $\mathcal{S}_{\mathrm{fit}}$ (raising T2T MOTA to 0.629), centralized fusion still gains 0.062 MOTA ($[0.026,0.096]$) and 0.021 IDF1 ($[-0.000,0.039]$), with 5.0 fewer duplicates per 100 windows ($[2.3,8.1]$).

In multi-radar windows, duplicates drop by 80.5\% (12.8 to 2.5 per 100 windows; $[-14.9,-6.2]$), concentrated in the frontal overlap, with fewer lateral identity switches (Fig.~\ref{fig:errmap}). Across \num{1827} mutually evaluable handovers, identity retention rises from 96.9\% to 99.0\% (+2.1 points, $[0.9,3.1]$); across all \num{2189} events, centralized and T2T retention are 85.8\% and 84.0\% ($[-0.4,3.6]$ points).

Although GM-PHD and matched T2T achieve higher recall, both incur far more ghosts and duplicates (Table~\ref{tab:objects}). Relative to matched T2T, the complete system cuts duplicates from 9.4 to 1.5 per 100 windows and achieves the highest pooled MOTA, IDF1, and HOTA (0.698 MOTA and 0.764 IDF1 on test). Single radar S3 has the fewest identity switches, ghosts, and duplicates with single-FoV coverage and no handovers, whereas the complete system gains 0.246 recall, 0.213 MOTA (pooled), and 0.388 LSTQ (test), confirming the value of complementary coverage.

Removing FoV-aware existence evidence significantly degrades all three metrics (Table~\ref{tab:ablation}); even against a FoV-unaware control retuned to a 0.15 uniform miss penalty on $\mathcal{S}_{\mathrm{fit}}$, the complete system matches MOTA and IDF1 while gaining 0.008 LSTQ ($[0.002,0.016]$) with fewer duplicates. Removing Doppler degrades all three metrics (significantly for LSTQ) and raises matched-object velocity error from 1.073 to 1.174 m/s (with Doppler minus without, $-0.101$ m/s, $[-0.150,-0.064]$), whereas replacing IMM with CV has modest effects. Acquisition-time processing eliminates full-cycle buffering delay (mean 18 ms, max 55 ms) at comparable MOTA to synchronous batching ($-0.002$, $[-0.005,0.000]$).
\subsection{Shared-Hypothesis-Driven Instance Segmentation}
\label{sec:results_ablation}
The complete and survival-separated systems share the highest test LSTQ of 0.724 (Table~\ref{tab:point}). While GNN-CV, GM-PHD, and PMBM yield slightly higher $S_{\mathrm{cls}}$ and $\mathrm{IoU}_{\mathrm{mov}}$, their association is weaker; the complete system exceeds PMBM, Radar Tracker, and matched T2T in $S_{\mathrm{assoc}}$ by 0.178, 0.089, and 0.069, respectively (published comparisons are descriptive). Under matched detections and labeling, single-score centralized fusion gains 0.030 LSTQ ($[0.018,0.042]$) over T2T via stronger association, and this advantage persists with per-radar front ends.

\begin{figure}[!t]
	\centering
	\includegraphics[width=\columnwidth]{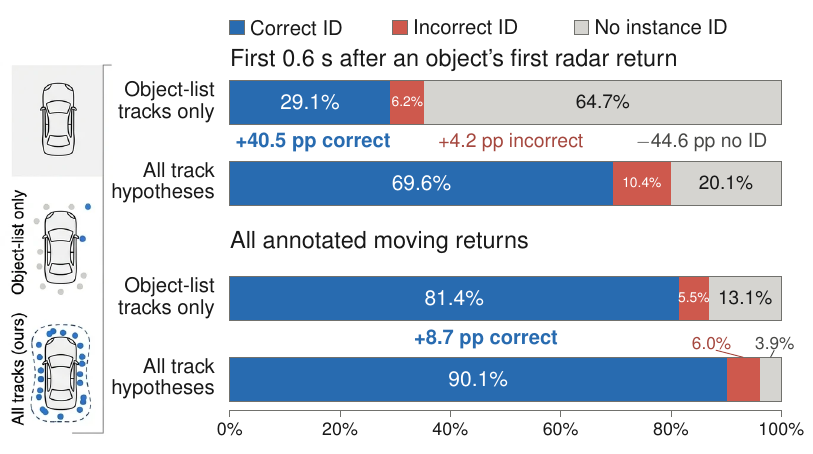}
	\caption{Moving-return labels from reported tracks or all live hypotheses on 28 sequences. The top panel covers the first \SI{0.6}{s} after object emergence, and the bottom panel covers all annotated moving returns. Percentages are rounded independently.}
	\label{fig:identity}
\end{figure}

\emph{Early identity assignment.} Using all live hypotheses raises the correct-label rate within 0.6 s of emergence from 29.1\% to 69.6\% and cuts unlabeled returns by 44.6 percentage points (Fig.~\ref{fig:identity}), while incorrect labels rise only from 6.2\% to 10.4\% ($\approx$\,10:1 gain-to-error ratio). Similar gains hold at 0.3 s (+41.3 points), 1.0 s (+34.4 points), and across all moving returns (+8.7 vs. +0.5 points). Earlier identities can support downstream perception during emergence, cut-ins, and handovers.

\emph{Labeling ablations.} Removing tentative-hypothesis labels or weak/unassigned return association significantly lowers LSTQ by 0.066 and 0.030, respectively, with negligible interaction (0.001, $[-0.001,0.003]$) and no effect on object tracks (Table~\ref{tab:ablation}). On the pooled split, restricting labels to reported tracks yields 0.628 LSTQ (at its best MOTA of 0.694) versus 0.713 LSTQ (at 0.691 MOTA) for single-score dual-output tracking, maintaining $\ge 0.066$ LSTQ gain across classifier thresholds 0.1--0.9 and without screening.
\subsection{Identity Continuity and Selective Object Reporting}
\label{sec:results_points}
\emph{Fragment reconciliation and screening.} Removing fragment reconciliation lowers MOTA and LSTQ by 0.116 and 0.101 (and reduces IDF1); singleton reassociation \eqref{eq:repair-singleton} drives most of this gain (0.115 MOTA, $[0.084,0.139]$) and cuts fragmentation per ground-truth trajectory from 0.79 to 0.34. Removing the classifier lowers MOTA by 0.059 without affecting return labels (Table~\ref{tab:ablation}).

\emph{Decoupled survival and reporting.} Retaining the nominal reporting penalty, detection-probability-aware survival raises test LSTQ from 0.708 to 0.724 ($[0.008,0.023]$) via stronger association, raises test IDF1 by 0.009 ($[0.003,0.017]$), and cuts identity switches by 0.09 per 100 windows ($[0.04,0.13]$). Pooled LSTQ rises from 0.713 to 0.727 (unrounded +0.015, $[0.007,0.021]$) with negligible change in MOTA ($-0.0002$, $[-0.004,0.003]$) or ghosts (Tables~\ref{tab:point} and~\ref{tab:objects}). Across 967 short point-level losses, decoupled survival preserves internal point identity in 61.4\% vs. 48.7\% of cases (+12.7 points, $[7.3,18.3]$ pooled; +11.7 points, $[5.5,17.8]$ test). Applying the same $P_D$ weighting inside a single score adds 1.5 ghosts per 100 windows on $\mathcal{S}_{\mathrm{fit}}$ ($[1.2,1.8]$), confirming the benefit of separating survival from reporting.

\emph{Detection-probability-gated reporting.} Over 0.2--3 s gaps between evaluable windows of the same object, applying $P_{D,r_k} \ge 0.5$ with $\gamma = 0.3$ raises recovery of the same reported ID from 31.3\% (349/\num{1116}) to 35.9\% (401/\num{1116}; +4.7 points, $[1.0,8.9]$) and cuts duplicates by 0.67 per 100 windows ($[-0.93,-0.42]$), while ghosts ($-0.09$, $[-0.57,0.72]$) and MOTA (0.691 to 0.702, 95\% CI $[-0.001,0.023]$) change modestly. A $2 \times 2$ decomposition shows that the reporting gate drives recovery (+8.2 points, $[5.0,12.1]$) at +1.6 ghosts ($[0.9,2.7]$), whereas tightening $\gamma = 0.3$ suppresses duplicates ($-0.75$, $[-1.02,-0.49]$) and removes 1.7 ghosts ($[1.4,2.1]$), yielding a positive MOTA interaction of 0.005 ($[0.002,0.009]$).
\subsection{Sensor Robustness and Cross-Platform Transferability}
\label{sec:results_robustness}
\emph{Sensor and timing robustness.} Without retuning, we test 34 degradations (4 single-radar failures, 3 odometry perturbations, 3 timestamp jitter settings, and 24 per-radar clock offsets). Single-score dual-output fusion outperforms GNN-CV in every case: timing errors up to $\pm 40$ ms shift MOTA by only $-0.003$ to $+0.007$, while radar failure reduces MOTA by up to 0.141, underscoring complementary coverage. Decoupled survival improves LSTQ in 33 of 34 cases. One-at-a-time perturbations of 24 front-end, labeling, and tracking parameters on $\mathcal{S}_{\mathrm{fit}}$ alter LSTQ by $-0.012$ to $+0.004$ and MOTA by $-0.022$ to $+0.009$, indicating low sensitivity.

\emph{Cross-platform transfer.} On 75 TruckScenes validation scenes~\cite{fent2024truckscenes}, the single-score system retains its learned weights and tuning, adapts only FoV and range to six truck-mounted radars (without a $P_D$ field), and reaches 0.248 MOTA---exceeding matched T2T by 0.155 ($[0.133,0.177]$) while cutting duplicates by $\approx$\,60\% (18.6 to 7.4 per 100 windows). Differences in hardware, mounting, clutter, and the presence of targets beyond 100 m contextualize the lower absolute MOTA. Fitting a platform-specific $P_D$ field on eight nonvalidation mini scenes raises survival-separated LSTQ from 0.395 to 0.421 ($[0.022,0.031]$), offering preliminary transfer evidence.

\emph{Limitations.} The single-score system recalls fewer pedestrians (0.684) than cars (0.828), motivating better association for nearby sparse targets. When only one radar detects an object within overlapping FoVs, weaker miss penalties trade recall against persistent ghosts, which better $P_D$ modeling could mitigate. Median normalized innovation squared (NIS) is 0.61 vs. a calibrated 2.37 reference, motivating covariance calibration and ego-odometry uncertainty propagation. Since $\mathcal{S}_{\mathrm{test}}$ was evaluated during development, fully blind cross-platform validation remains open.
% ---------------------------------------------------------------------------
\section{Conclusion}
\label{sec:conclusion}
We present a unified hypothesis-driven framework for asynchronous radar tracking and identity-consistent point cloud segmentation. Geometry- and visibility-aware fusion maintains shared hypotheses at scan acquisition times. Live hypotheses supply early return identities, and fragment reconciliation with separate survival and reporting scores preserves those identities through gaps. RadarScenes results show higher tracking accuracy, fewer duplicates, and stronger instance association. TruckScenes results support transfer of the single-score system without retraining after adapting sensor coverage. Future work includes uncertainty calibration, adaptive detection-probability modeling, and independent cross-platform validation.

\FloatBarrier
\IEEEtriggeratref{19}
\bibliographystyle{IEEEtran}
\bibliography{refs}
\end{document}